\def\CLASSINPUTinnersidemargin{1in}
\def\CLASSINPUToutersidemargin{1in}
\def\CLASSINPUTtoptextmargin{1in}
\def\CLASSINPUTbottomtextmargin{1.05in}
\documentclass[10pt,journal,letterpaper]{IEEEtran}
\usepackage[T1]{fontenc}
\usepackage{amsmath,amssymb}
\usepackage{graphicx}
\usepackage{array,booktabs,multirow}
\usepackage{cite}
\usepackage{url}
\usepackage[protrusion=false]{microtype}
\usepackage{adjustbox}
\usepackage{placeins}
\usepackage[hidelinks]{hyperref}
\usepackage[capitalise,noabbrev,nameinlink]{cleveref}
\crefname{figure}{Fig.}{Figs.}
\Crefname{figure}{Fig.}{Figs.}
\crefname{table}{Table}{Tables}
\crefname{equation}{equation}{equations}
\graphicspath{{figures/}}
\newcommand{\pmstd}[1]{\ensuremath{{}_{\pm0.#1}}}
\newcommand{\eg}{e.g.}

\hypersetup{
  pdftitle={Demographic-Guided Representation Learning with Diagnostic Consistency for Multi-Label Fundus Classification},
  pdfauthor={Qingshan Hou, Fan Wu, Min Xue, Xuhui Huang, Meng Wang, Huazhu Fu, Jianguo Ju},
  pdfsubject={arXiv preprint}
}
\begin{document}
\bstctlcite{IEEEtranBSTcontrol}
\title{Demographic-Guided Representation Learning with Diagnostic Consistency for Multi-Label Fundus Classification}
\author{Qingshan Hou, Fan Wu, Min Xue, Xuhui Huang$^{*}$,\\
Meng Wang, Huazhu Fu, and Jianguo Ju$^{*}$%
\thanks{\raggedright $^{*}$Corresponding authors: Xuhui Huang and Jianguo Ju.}%
\thanks{\raggedright Qingshan Hou, Fan Wu, Min Xue, and Xuhui Huang are with
Taiyuan University of Technology, China
(e-mail: \mbox{\href{mailto:houqingshancv@gmail.com}{houqingshancv@gmail.com}};
\mbox{\href{mailto:huangxuhui@tyut.edu.cn}{huangxuhui@tyut.edu.cn}}).}%
\thanks{\raggedright Meng Wang is with the National University of Singapore, Singapore.}%
\thanks{\raggedright Huazhu Fu is with the Agency for Science, Technology and Research (A*STAR), Singapore.}%
\thanks{\raggedright Jianguo Ju is with Xi'an University of Science and Technology, China
(e-mail: \mbox{\href{mailto:jianguoju@xust.edu.cn}{jianguoju@xust.edu.cn}}).}}
\markboth{}{}
\maketitle
\begin{abstract}
Color fundus photography provides a non-invasive means of screening and monitoring ocular diseases. Although deep learning has advanced automated fundus image analysis, jointly recognizing multiple coexisting conditions remains challenging because of imbalanced label distributions, partially overlapping disease labels, and inconsistent predictions. We propose $C^2Net$, a unified cross-task contrastive learning network for multi-label disease classification from fundus images. $C^2Net$ integrates demographic supervision, label-aware representation learning, and diagnostic consistency regularization within a shared learning framework. First, a multi-task architecture jointly optimizes disease classification, gender prediction, and age estimation, allowing demographic supervision to inform the shared visual representation. Second, a multi-label contrastive objective weights positive image pairs according to the overlap between their label sets, while a label-specific focal loss addresses class imbalance and emphasizes difficult examples. Third, a diagnostic consistency mechanism combines default classification and conflict suppression to discourage empty predictions and simultaneous normal--abnormal outputs. Evaluations on ODIR-5K and MuReD yield macro-F1 scores of 0.710 and 0.792, respectively, exceeding the strongest compared baselines by 2.2 and 6.2 percentage points. Ablation studies further examine the contributions of auxiliary demographic tasks, label-aware learning objectives, and consistency regularization. These results support $C^2Net$ as a unified approach to multi-label fundus image classification.
\end{abstract}

\section{Introduction}

\begin{figure*}[t]
    \centering
    \includegraphics[width=0.9\textwidth]{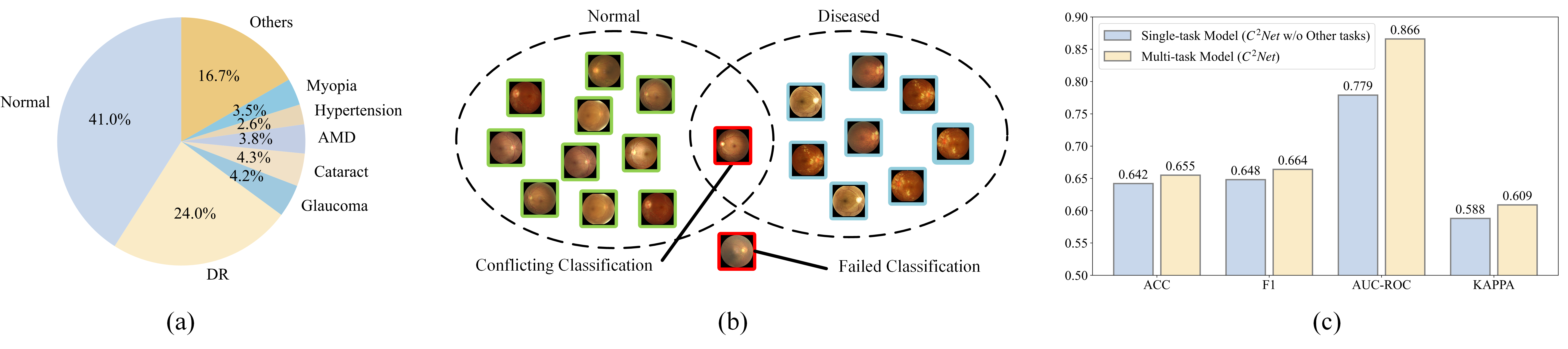}
    \caption{(a) Proportions of different retinal disease categories in the ODIR dataset~\cite{li2021benchmark}. (b) Examples of contradictory predictions and failures to assign a diagnostic label. (c) Performance comparison between multi-task and single-task models.}
    \label{Figure1}
\end{figure*}

\IEEEPARstart{C}{olor} fundus photography (CFP) provides a non-invasive and accessible means of examining the posterior segment of the eye, making it an important tool for ocular disease screening and monitoring~\cite{hossain2025early,lin2025cross}. Recent advances in deep learning have improved automated fundus image analysis through disease classification, image enhancement, and representation learning~\cite{hou2024clinical,hou2024collaborative,hou2022image}. However, clinical screening extends beyond identifying an isolated disease: a single examination may reveal several coexisting abnormalities that must be assessed together. Although disease-specific approaches have achieved promising results~\cite{li2025kmocol,refat2026vr}, deploying a separate model for each condition increases development and maintenance costs and fragments the screening workflow. Multi-label classification offers a unified formulation for this setting by allowing multiple diagnoses to be inferred from fundus images within a shared model.

The central challenge, however, is not simply to accommodate more diagnostic labels. A useful screening model must learn representations that support heterogeneous disease patterns, distinguish conditions with markedly different prevalence, and produce a coherent set of diagnostic outputs. These requirements connect three aspects of learning that are often considered separately: the supervision used to shape visual representations, the relationships between samples with overlapping diagnoses, and the compatibility of the predicted labels. Improving the visual backbone alone does not explicitly address all three.

First, diagnostic labels provide essential but incomplete supervision for learning representations from fundus images. Demographic characteristics, including age and gender, have documented associations with ocular conditions and may provide complementary learning signals~\cite{bai2021influence,wijayanti2023analysis}. This motivates a multi-task formulation in which disease classification shares visual representations with auxiliary age estimation and gender prediction. Rather than supplying demographic metadata directly to the disease classifier, these image-based auxiliary tasks shape the shared encoder through joint optimization. They therefore offer a way to enrich disease-oriented representation learning with demographic supervision, as motivated by the comparison in Fig.~\ref{Figure1}(c).

Second, multi-label disease recognition must account for both imbalanced supervision and partial semantic overlap. In ODIR-5K, several disease categories, including glaucoma, each represent less than 5\% of the samples (Fig.~\ref{Figure1}(a)). This imbalance can favor prevalent categories and abundant negative examples during training. At the same time, two images may share one diagnosis while differing in others, making a binary same-class/different-class relationship insufficient to describe their semantic similarity. Although existing studies have advanced multi-label contrastive learning and long-tailed classification~\cite{zhang2024multi,park2023robust}, fundus screening calls for learning objectives that account for overlapping disease labels while balancing their contributions to optimization.

Third, accurate individual label predictions do not necessarily yield a coherent diagnostic interpretation. A model may simultaneously predict ``Normal'' and a disease label, despite their incompatibility under the dataset's annotation scheme. Alternatively, low confidence across all categories may leave an image without any predicted label after thresholding (Fig.~\ref{Figure1}(b)). These outcomes reflect distinct limitations---contradictory label assignments and failures to assign a diagnostic category---that aggregate classification metrics alone do not fully characterize. Reliable multi-label screening therefore requires attention not only to which labels are predicted, but also to whether the resulting label set is internally consistent.

To address these interconnected challenges, we propose a unified Cross-Task Contrastive Learning Network ($C^2Net$) for multi-label ocular disease screening. The framework combines demographic supervision at the task level, label-aware contrastive learning at the representation level, and diagnostic consistency regularization at the output level. A shared Vision Transformer encoder jointly supports disease classification, gender prediction, and age estimation, allowing auxiliary demographic supervision to inform the representations used for diagnosis. Within the disease branch, a multi-label contrastive objective uses label intersection-over-union to weight the alignment of samples with overlapping diagnoses, while separating samples with disjoint label sets. A class-weighted, label-specific focal loss complements this objective by addressing imbalanced classification supervision and emphasizing difficult examples.

We further introduce a diagnostic consistency mechanism comprising Default Classification and Conflict Suppression. Default Classification encourages assignment to the ``Other'' category when confidence in the remaining categories is low, whereas Conflict Suppression penalizes simultaneous normal and disease predictions. These complementary objectives regularize category assignment and label compatibility during training. By integrating them with demographic supervision and label-aware representation learning, $C^2Net$ addresses both disease recognition and the coherence of the resulting diagnostic outputs within a single framework.

Our main contributions are summarized as follows:
\begin{enumerate}
    \item We propose $C^2Net$, a unified framework that combines multi-label disease classification with image-based gender prediction and age estimation. Through a shared encoder, auxiliary demographic supervision informs visual representation learning for multi-disease screening.

    \item We integrate a label-overlap-weighted contrastive objective with a class-weighted, label-specific focal loss. The two objectives jointly account for partial semantic agreement between multi-label samples and imbalanced supervision across disease categories.

    \item We develop a diagnostic consistency mechanism with complementary Default Classification and Conflict Suppression objectives, encouraging category assignment for low-confidence predictions and discouraging incompatible normal--disease outputs.

\end{enumerate}

\section{Related Work}
\label{sec:related}

\subsection{Multi-Label Fundus Image Classification}

Multi-label classification supports ocular screening by allowing coexisting conditions to be identified within a unified model. General-purpose methods such as C-Tran~\cite{lanchantin2021general} and Query2Label~\cite{liu2021query2label} use transformers to model visual--label interactions and extract category-specific features, respectively. In ophthalmic imaging, Rodr\'iguez et al.~\cite{rodriguez2023multi} investigate transformer-based multi-label retinal disease classification, providing a directly relevant foundation for fundus-based multi-disease recognition. Recent fundus studies further explore hybrid multi-label
architectures~\cite{merlin2025hdmccnet} and clinical-report-guided
pretraining with RET-CLIP~\cite{du2024retclip}.
These approaches motivate richer visual representations,
while $C^2Net$ focuses on jointly incorporating demographic
auxiliary supervision and diagnostic consistency into
multi-label learning. These studies advance the modeling of multiple diagnostic labels, while the compatibility of the resulting predictions remains a complementary concern. In particular, normal and disease labels should not be simultaneously assigned when ``Normal'' denotes the absence of annotated abnormalities. Building on multi-label recognition, $C^2Net$ incorporates demographic auxiliary supervision and diagnostic consistency regularization to support both disease discrimination and coherent label assignments.

\subsection{Multi-Task Learning with Demographic Supervision}

Multi-task learning uses related objectives to shape shared representations. In fundus image analysis, Hou et al.~\cite{hou2022image} combine image enhancement and disease classification through quality-guided collaborative learning, illustrating the utility of complementary supervision. Demographic information offers another relevant source of supervision: Bai et al.~\cite{bai2021influence} investigate the use of age and gender information in diabetic retinopathy diagnosis. Such work motivates examining whether demographic tasks can assist disease-oriented representation learning. In $C^2Net$, age estimation and gender prediction are auxiliary image-based tasks jointly optimized with multi-label disease classification. Demographic information therefore enters training through auxiliary targets rather than being supplied directly as additional classifier inputs. This formulation enables the shared encoder to receive complementary supervision, while the contribution of each auxiliary task is evaluated through ablation studies.

\subsection{Contrastive and Imbalance-Aware Learning}

Supervised contrastive learning organizes representations using class-based positive and negative relationships~\cite{khosla2020supervised}. In multi-label settings, however, samples may share only a subset of their labels, motivating objectives that account for partial semantic agreement~\cite{zhang2024multi}. Medical applications include TA-DCL~\cite{zhang2023triplet}
and label-correlation-guided feature learning
~\cite{zhang2024label}, which extend contrastive representation
learning to multi-label diagnosis. A related challenge is imbalanced supervision: focal loss reduces the contribution of easy examples~\cite{lin2017focal}, while robust asymmetric loss addresses multi-label long-tailed learning~\cite{park2023robust}. More recent studies address long-tailed recognition through
multi-label supervised contrastive enhancement for retinal
diseases~\cite{li2024mscelt} and weighted stratification
based on disease frequency and co-occurrence
~\cite{lin2026weighted}. These approaches motivate complementary treatment of representation learning and label-wise optimization. Building on these advances, $C^2Net$ integrates
label-overlap-weighted contrastive learning and a
label-specific focal objective with demographic auxiliary
tasks and explicit regularization of prediction coverage
and normal--disease compatibility.

\section{Methodology}
\label{sec:method}
\begin{figure*}[!t]
    \centering
    \includegraphics[width=0.9\textwidth]{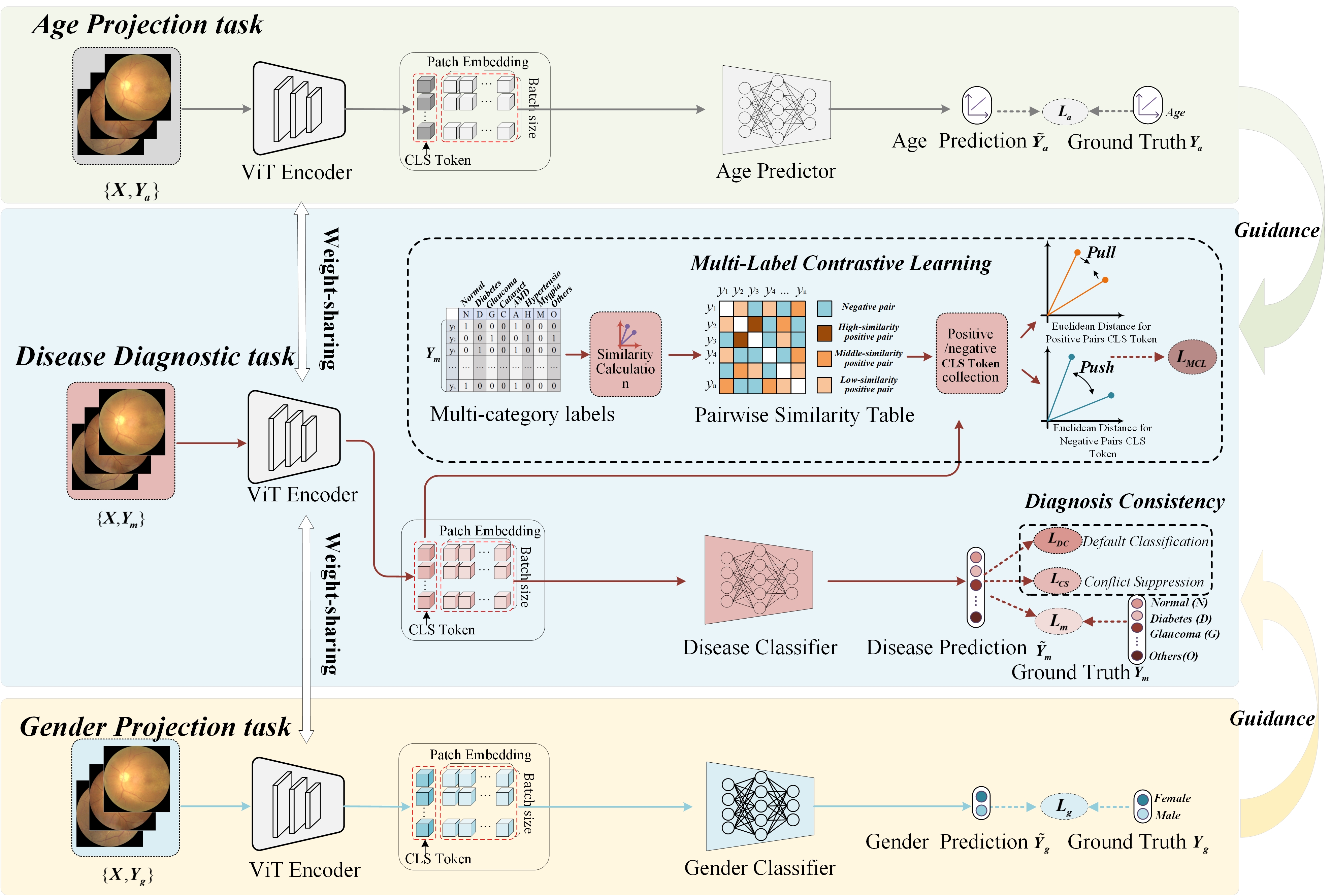}
    \caption{Overview of $C^2Net$. A shared ViT encoder supports disease
classification, gender prediction, and age estimation.
The disease branch combines label-aware contrastive learning,
a multi-label focal loss, and diagnostic consistency
regularization, while demographic tasks provide auxiliary
supervision to the encoder.
    }
    \label{overview}
\end{figure*}

Fig.~\ref{overview} presents the architecture of $C^2Net$, a unified multi-task framework for multi-label ocular disease classification.
The framework combines three complementary sources of supervision:
demographic auxiliary tasks that inform the shared visual
representation, disease-oriented objectives that account for label
overlap and class imbalance, and consistency constraints that
regularize diagnostic outputs.
We first describe the shared architecture and its task-specific
prediction heads. We then introduce the multi-label contrastive
objective and focal loss used in the disease branch, followed by the
diagnostic consistency mechanism. Finally, we combine these components
into a joint optimization objective.

\subsection{Multi-Task Learning Framework}
\label{sec:architecture}

Motivated by the associations between ocular diseases and demographic
characteristics~\cite{bai2021influence,wijayanti2023analysis}, we adopt
a hard parameter-sharing architecture that jointly learns disease
classification, gender prediction, and age estimation. The demographic
tasks provide auxiliary supervision for the encoder, allowing the
shared representation to be optimized beyond disease labels alone.
Given a dataset $\{X,Y\}$, we organize its supervision into three
task-specific components: $\{X,Y_m\}$ for disease classification,
$\{X,Y_g\}$ for gender prediction, and $\{X,Y_a\}$ for age estimation.
For each image, the disease annotation is a multi-hot vector in
$\{0,1\}^{C}$, where $C$ denotes the number of diagnostic categories.
This formulation accommodates the presence of multiple conditions
within the same image.

All tasks use a shared ViT encoder $E$ to extract visual
representations  $F = E(X)$.
The self-attention mechanism enables information exchange across
spatially separated retinal regions, supporting the representation
of both local abnormalities and broader anatomical context.
The resulting features are passed to task-specific prediction heads.
The disease head $H_d$ produces $\tilde{Y}_m$, while $H_g$ and $H_a$
produce gender predictions $\tilde{Y}_g$ and age estimates
$\tilde{Y}_a$, respectively
    $\tilde{Y}_m = H_d(F), 
    \tilde{Y}_g = H_g(F), 
    \tilde{Y}_a = H_a(F).$
The shared encoder receives supervision from all three tasks, whereas
the separate heads accommodate their different prediction targets.
Age and gender are therefore used as auxiliary training targets rather
than additional inputs to the disease classifier.

Within this architecture, the disease branch is optimized at both the
representation and classification levels. Multi-label contrastive
learning models relationships between images with overlapping
diagnoses, while the focal objective adjusts label-wise supervision
under class imbalance.

\subsubsection{Multi-Label Contrastive Learning}

In multi-label classification, two images may share some diagnoses
while differing in others. Treating all overlapping label sets as
equally similar would overlook these differences. We therefore use
the degree of label overlap to weight the alignment between image
representations.

For a mini-batch $X=\{x_i\}_{i=1}^{n}$ with disease annotations
$Y_m=\{y_i\}_{i=1}^{n}$, two distinct samples form a positive pair if
they share at least one label and a negative pair otherwise. Here,
$n$ is the batch size. The contrastive objective is constructed in
two stages: computing pairwise label similarity and using this
similarity to guide feature learning.

\paragraph{Pairwise label similarity.}
We construct a similarity matrix $S\in\mathbb{R}^{n\times n}$ whose
entries measure the overlap between disease annotations. For samples
$x_i$ and $x_j$, the similarity score is defined using label
intersection-over-union
   $ s_{ij} =
    \frac{|y_i \cap y_j|}{|y_i \cup y_j|}$.
The intersection and union operate on the sets of active labels in
the corresponding multi-hot vectors. A larger $s_{ij}$ indicates
greater agreement between the two diagnostic label sets.
The positive and negative pair sets are defined as
\begin{equation}
\begin{aligned}
S^+ &= \{(i,j)\mid i\neq j,\ s_{ij}>0\},\\
S^- &= \{(i,j)\mid i\neq j,\ s_{ij}=0\}.
\end{aligned}
\label{eq:pairs}
\end{equation}

For positive pairs, $s_{ij}$ serves as a continuous alignment weight,
so that pairs with greater label overlap receive stronger attraction.
Negative pairs have no shared labels and are handled by a separate
distance-based term.

\paragraph{Contrastive objective.}
The shared encoder $E$ produces a matrix of CLS token representations
$C\in\mathbb{R}^{n\times d}$, where $d$ is the feature dimension and
$c_i$ denotes the representation of $x_i$. The distance between two
samples is measured as
    $d_{ij} = \|c_i-c_j\|_2$.
For positive pairs, the alignment loss is
\begin{equation}
     L^+ =
    \frac{1}{|S^+|}
    \sum_{(i,j)\in S^+} s_{ij}d_{ij}^{2}.
\label{eq:positive}
\end{equation}
This term encourages samples with overlapping diagnoses to have
similar representations, with the strength of alignment determined
by their label similarity.
For negative pairs, we use the distance-based term
\begin{equation}
     L^- =
    \frac{1}{|S^-|}
    \sum_{(i,j)\in S^-}
    \max\!\left(0,(m-d_{ij})^2\right),
\label{eq:negative}
\end{equation}
where $m$ controls the distance penalty for samples with disjoint
label sets. The pair-set averages above describe the two components
when the corresponding sets are nonempty.

To account for variation in the number of positive and negative
partners associated with each sample, the final objective normalizes
the two contributions separately for each anchor:
\begin{equation}
\begin{gathered}
\mathcal{L}_{\mathrm{MCL}} = \sum_{i=1}^{n}\Bigg(
\frac{\sum_{j\neq i}s_{ij}d_{ij}^{2}}{\max(N_i^+,1)}\\
+\frac{\sum_{j\neq i}\mathbb{I}(s_{ij}=0)\max(0,(m-d_{ij})^2)}{\max(N_i^-,1)}
\Bigg).
\end{gathered}
\label{eq:mcl}
\end{equation}
Here, $ N_i^+ = \sum_{j\neq i}\mathbb{I}(S_{ij}>0)$, $ N_i^- = \sum_{j\neq i}\mathbb{I}(S_{ij}=0)$ are the numbers of positive and negative partners for anchor $i$,
respectively, with $S_{ij}=s_{ij}$. The indicator function
$\mathbb{I}(\cdot)$ returns one when its condition holds and zero
otherwise. Using $\max(N_i^+,1)$ and $\max(N_i^-,1)$ avoids division
by zero when an anchor has no positive or negative partners.

\subsubsection{Multi-Label Focal Loss}

The contrastive objective organizes relationships between image
representations, but it does not directly balance the classification
supervision associated with each diagnostic label. We therefore
complement it with a multi-label focal loss that accounts for
differences in label frequency and example difficulty.
The loss combines a frequency-based weight $w_j$, a label-specific
balance factor $\alpha_j$, and a focusing parameter $\gamma_j$.
For a given sample, it is defined as
\begin{equation}
\begin{aligned}
\mathcal{L}_{m}
&= -\sum_{j=1}^{C} w_j \Big[
\alpha_j\mathbb{I}(y_j=1)
(1-p_j)^{\gamma_j}\log p_j
\\
&\quad +
(1-\alpha_j)\mathbb{I}(y_j=0)
p_j^{\gamma_j}\log(1-p_j)
\Big].
\end{aligned}
\label{eq:focal}
\end{equation}

Here, $y_j$ is the ground-truth label and $p_j$ is the predicted
probability for category $j$. The frequency-based weight is
   $w_j = \frac{N_j^-}{N_j^+}$,
where $N_j^+$ and $N_j^-$ denote the numbers of positive and negative
training samples for label $j$, respectively.

The three factors play complementary roles. The weight $w_j$ adjusts
the overall contribution of each label according to its
positive--negative frequency ratio, while $\alpha_j$ controls the
relative weighting of its positive and negative terms. The factors
$(1-p_j)^{\gamma_j}$ and $p_j^{\gamma_j}$ reduce the contribution of
well-classified examples, placing greater emphasis on difficult
predictions. Together with $\mathcal{L}_{\mathrm{MCL}}$, this objective
provides both representation-level and label-wise supervision.

\subsection{Diagnosis Consistency Mechanism}
\label{sec:consistency_method}

The preceding objectives promote disease discrimination, but they do
not explicitly constrain the compatibility of the predicted labels.
Two undesirable outcomes may still occur: an image may receive low
confidence across all categories, or it may be simultaneously assigned
normal and disease predictions.
We address these outcomes using two complementary regularizers:
Default Classification (DC) and Conflict Suppression (CS). Throughout
this subsection, class $1$ denotes ``Normal'' and class $C$ denotes
``Other''. The logit for category $j$ of sample $i$ is written as
$l_i^{(j)}$, and $\sigma(\cdot)$ denotes the sigmoid function.

\textbf{Default Classification.}
Low confidence across all diagnostic categories can result in an
empty prediction set after thresholding. DC discourages this outcome
by coupling confidence in the first $C-1$ categories with confidence
in the ``Other'' category:
\begin{equation}
\mathcal{L}_{DC}
=
\frac{1}{n}\sum_{i=1}^{n}
\left[
1-\sigma\!\left(\max_{j<C}l_i^{(j)}\right)
\right]
\left[
1-\sigma\!\left(l_i^{(C)}\right)
\right].
\label{eq:dc}
\end{equation}

The penalty is large when both the highest confidence among the first
$C-1$ categories and the confidence in ``Other'' are low. When the
former remains low, minimizing this term encourages a higher
probability for ``Other''. Alternatively, increasing confidence in
one of the first $C-1$ categories also reduces the penalty. DC thus
regularizes prediction coverage within the defined label space.

\textbf{Conflict Suppression.}
When ``Normal'' denotes the absence of annotated abnormalities,
its simultaneous activation with a disease label constitutes an
inconsistent prediction. CS penalizes this co-activation by coupling
the normal probability with the highest probability among the
remaining categories:
\begin{equation}
\mathcal{L}_{CS}
=
\frac{1}{n}\sum_{i=1}^{n}
\frac{
\sigma(l_i^{(1)})
\cdot
\max_{j>1}\sigma(l_i^{(j)})
}{
\sigma(l_i^{(1)})
+
\max_{j>1}\sigma(l_i^{(j)})
}.
\label{eq:cs}
\end{equation}

The penalty increases when both normal and abnormal predictions
are strongly activated and decreases when either becomes small.
Consequently, CS discourages incompatible normal--disease outputs
without preventing multiple disease labels from being predicted
together.

DC and CS address different aspects of diagnostic consistency:
DC discourages uniformly low-confidence outputs, whereas CS reduces
conflicting label assignments. Both are optimized jointly with the
disease classification objectives as soft training constraints.

\subsection{The Final Objective Function}
\label{sec:final_objective}

The complete training objective combines the disease branch with
the two auxiliary demographic tasks:
\begin{equation}
\begin{gathered}
\mathcal{L} = \mathcal{L}_{d}+\beta_1\mathcal{L}_{g}+\beta_2\mathcal{L}_{a},\\
\mathcal{L}_{d} = \sigma_1\mathcal{L}_{MCL}+\sigma_2\mathcal{L}_{m}+\sigma_3\mathcal{L}_{DC}+\sigma_4\mathcal{L}_{CS}.
\end{gathered}
\label{eq:objective}
\end{equation}

Here, $\mathcal{L}_{g}$ is the binary cross-entropy (BCE) loss for
gender prediction, and $\mathcal{L}_{a}$ is the mean absolute error
(MAE) loss for age estimation.
Within the disease branch, $\sigma_1$, $\sigma_2$, $\sigma_3$, and
$\sigma_4$ control the contributions of contrastive learning,
multi-label classification, default classification, and conflict
suppression, respectively. The coefficients $\beta_1$ and $\beta_2$
balance the auxiliary demographic objectives against disease
classification.
Joint optimization allows all three tasks to update the shared
encoder, while each prediction head is trained for its corresponding
target. In this way, demographic supervision, label-aware
representation learning, and diagnostic consistency are integrated
within a single training framework.

\section{Experiments}
\label{sec:experiments}

We evaluate $C^2Net$ on two fundus image benchmarks to examine
its performance in multi-label ocular disease classification.
The experiments address three questions: how the proposed framework
compares with existing methods, how demographic auxiliary tasks
and disease-learning objectives contribute to performance, and
how diagnostic consistency regularization affects prediction
quality. 

\subsection{Datasets and Implementation Details}
\label{sec:setup}

\textbf{Datasets.}
We conduct experiments on ODIR-5K~\cite{li2021benchmark}
and MuReD~\cite{rodriguez2023multi}.
ODIR-5K contains 5,000 pairs of binocular fundus images with
annotations for eight diagnostic categories and demographic
metadata. We use a 7:1:2 split for training, validation, and testing.
MuReD comprises 2,208 fundus images covering 20 hierarchical
categories. Together, the two datasets provide complementary
settings for evaluating multi-label disease recognition.

\textbf{Network and optimization.}
All images are resized to $256\times256$, and the batch size is
set to 32. We use a ViT-B/16 encoder pretrained on ImageNet-21K
and train the model for 100 epochs using Adam, with an initial
learning rate of $10^{-4}$ and weight decay of $5\times10^{-2}$.
The learning-rate schedule consists of a 10-epoch warmup followed
by cosine decay to $10^{-6}$.
The auxiliary task weights $\beta_1$ and $\beta_2$ and the
disease-branch weights $\sigma_1$, $\sigma_2$, $\sigma_3$,
and $\sigma_4$ balance the corresponding learning objectives.
We use $\beta_1=0.1$ and $\beta_2=0.03$. At epoch $t$ of
$T=100$, the disease-branch weights follow $\sigma_1=t/T$,
$\sigma_2=6(1-0.75t/T)$, and
$\sigma_3=\sigma_4=1.5(1-0.75t/T)$.

\textbf{Focal-loss configuration.}
The label-specific parameters $\alpha_j$ and $\gamma_j$
are tuned using Bayesian search with
Optuna~\cite{akiba2019optuna}. Initial values, search
spaces, search budget, and selected settings are
provided in Section~\ref{sec:focal}.

\textbf{Evaluation protocol.}
We report mean results over three random seeds,
$\{42,123,456\}$, using macro-averaged precision (AP),
recall (AR), F1-score (AF1), Cohen's kappa (AK),
and accuracy (ACC).

\subsection{Comparison with Existing Methods}
\label{sec:comparison}

Table~\ref{tab:comparison} compares $C^2Net$ with seven methods
covering a conventional visual baseline, general multi-label
classifiers, medical image classification approaches, and
ophthalmic foundation models. $C^2Net$ achieves the highest
reported mean values across all five metrics on both datasets.
The magnitude and distribution of these gains differ between
ODIR-5K and MuReD, as discussed below.

\textbf{Results on ODIR-5K.}
$C^2Net$ achieves an AF1 of 0.710, exceeding the strongest
competing result of 0.688 by 2.2 percentage points.
It also improves AP from 0.704 to 0.733 and AR from 0.674
to 0.699, corresponding to gains of 2.9 and 2.5 percentage
points, respectively. The concurrent improvements in precision
and recall indicate that the AF1 gain is accompanied by stronger
performance on both metrics.
AK increases from the best competing value of 0.615 to 0.654,
whereas ACC improves more modestly, from 0.642 to 0.645.
This difference highlights the value of reporting several
metrics: the relatively small accuracy gain does not fully
reflect the improvements observed in macro-averaged precision,
recall, and F1.

\textbf{Results on MuReD.}
On MuReD, $C^2Net$ achieves an AF1 of 0.792, compared with
the strongest competing result of 0.730, yielding a
6.2-percentage-point improvement. The largest gain is observed
in AR, which increases from 0.704 to 0.791, while AP also
improves from 0.791 to 0.800. Thus, the substantial recall
improvement is accompanied by a smaller increase in precision.
The model additionally achieves an AK of 0.759 and an ACC
of 0.689, exceeding the corresponding best competing values
of 0.709 and 0.664 by 5.0 and 2.5 percentage points.
The higher AK indicates improved chance-corrected agreement
with the reference labels. Across the two datasets, these
results support the effectiveness of the complete framework;
the contribution of individual components is examined
separately in the ablation studies.

\begin{table*}[!t]
    \centering
    \small
    \setlength{\tabcolsep}{1pt}
    \caption{Comparison of the Performance of Multi-Label Diagnostics Based on ODIR and MuReD Datasets}
    \label{tab:comparison}
    
    \begin{adjustbox}{max width=\linewidth}
\begin{tabular}{lcccccccccc}
        \toprule
        \textbf{dataset} & \multicolumn{5}{c}{\textbf{ODIR}} & \multicolumn{5}{c}{\textbf{MuReD}} \\
        \midrule 
        \textbf{Methods} & \textbf{AP} & \textbf{AR} & \textbf{AF1} & \textbf{AK} & \textbf{ACC} & \textbf{AP} & \textbf{AR} & \textbf{AF1} & \textbf{AK} & \textbf{ACC}   \\
        \midrule
        ResNet-50 & $0.631_{\pm.007}$ & $0.554_{\pm.008}$ & $0.590_{\pm.007}$ & $0.541_{\pm.008}$ & $0.512_{\pm.007}$ & $0.718_{\pm.007}$ & $0.608_{\pm.009}$ & $0.659_{\pm.008}$ & $0.634_{\pm.007}$ & $0.548_{\pm.008}$ \\
        AnaXNet\cite{agu2021anaxnet} & $0.648_{\pm.006}$ & $0.571_{\pm.007}$ & $0.607_{\pm.006}$ & $0.568_{\pm.007}$ & $0.520_{\pm.006}$ & $0.733_{\pm.007}$ & $0.621_{\pm.008}$ & $0.672_{\pm.007}$ & $0.661_{\pm.006}$ & $0.562_{\pm.007}$ \\
        C-Tran\cite{lanchantin2021general} & $0.678_{\pm.005}$ & $0.625_{\pm.006}$ & $0.651_{\pm.005}$ & $0.597_{\pm.006}$ & $0.567_{\pm.005}$ & $0.772_{\pm.006}$ & $0.683_{\pm.007}$ & $0.725_{\pm.005}$ & $0.709_{\pm.006}$ & $0.606_{\pm.005}$ \\
        Q2L\cite{liu2021query2label} & $0.658_{\pm.006}$ & $0.615_{\pm.007}$ & $0.636_{\pm.006}$ & $0.577_{\pm.007}$ & $0.556_{\pm.006}$ & $0.747_{\pm.007}$ & $0.650_{\pm.008}$ & $0.698_{\pm.006}$ & $0.673_{\pm.007}$ & $0.577_{\pm.006}$ \\
        RETFound\cite{zhou2023foundation} & $0.679_{\pm.005}$ & $0.604_{\pm.006}$ & $0.634_{\pm.005}$ & $0.572_{\pm.006}$ & $0.600_{\pm.005}$ & $0.791_{\pm.005}$ & $0.690_{\pm.006}$ & $0.725_{\pm.005}$ & $0.684_{\pm.005}$ & $0.640_{\pm.005}$ \\
        TA-DCL\cite{zhang2023triplet} & $0.704_{\pm.006}$ & $0.674_{\pm.007}$ & $0.688_{\pm.006}$ & $0.615_{\pm.007}$ & $0.589_{\pm.006}$ & $0.601_{\pm.008}$ & $0.509_{\pm.009}$ & $0.551_{\pm.008}$ & $0.537_{\pm.008}$ & $0.439_{\pm.009}$ \\
        VisionFM\cite{qiu2024visionfm} & $0.696_{\pm.005}$ & $0.618_{\pm.006}$ & $0.648_{\pm.005}$ & $0.588_{\pm.006}$ & $0.642_{\pm.005}$ & $0.767_{\pm.006}$ & $0.704_{\pm.006}$ & $0.730_{\pm.005}$ & $0.688_{\pm.006}$ & $0.664_{\pm.005}$ \\
        $C^2Net$(ours) & $\textbf{0.733}_{\pm.004}$ & $\textbf{0.699}_{\pm.005}$ & $\textbf{0.710}_{\pm.003}$ & $\textbf{0.654}_{\pm.004}$ & $\textbf{0.645}_{\pm.003}$ & $\textbf{0.800}_{\pm.003}$ & $\textbf{0.791}_{\pm.005}$ & $\textbf{0.792}_{\pm.004}$ & $\textbf{0.759}_{\pm.004}$ & $\textbf{0.689}_{\pm.003}$ \\
        \bottomrule
    \end{tabular}
\end{adjustbox}
\end{table*}

\subsection{Per-Class Performance Analysis}
\label{sec:perclass}
\cref{tab:perclass} breaks down the results of Table~\ref{tab:comparison} by label.
On ODIR-5K, $C^2Net${} improves F1 over TA-DCL on seven of the eight labels. The largest
gains are obtained for the rare categories glaucoma ({+4.1} points) and AMD
({+4.0}), followed by DR ({+3.3}) and hypertensive retinopathy ({+2.8}),
which is consistent with the purpose of the label-specific focal loss. The visually
distinctive cataract and myopia classes are already recognized well by the baseline
and improve only slightly. ``Others'' is the only label with a lower F1
({$-$1.5}): it aggregates heterogeneous abnormalities and is also the target of
Default Classification, which raises its recall ({0.516$\rightarrow$0.560}) at
the cost of precision. Hypertensive retinopathy remains the most difficult specific
disease (F1 {0.468}) because its signs are subtle and overlap with those of DR.
On MuReD, the gains over VisionFM are largest for AMD and drusen ({+10.8} F1
points each), media haze ({+7.8}), and ODC ({+6.3}), and they are driven mainly
by recall, matching the macro-level AR gain of 8.7 points in Table~\ref{tab:comparison}.

\begin{table*}[!t]
\centering
\caption{Per-Class Results on the Test Sets (Mean over Three Seeds). For each dataset,
the strongest compared method in Table~\ref{tab:comparison} is used as the baseline. Bold marks
the better value. The macro rows reproduce AP/AR/AF1/AK from Table~\ref{tab:comparison}.}
\label{tab:perclass}
\footnotesize
\setlength{\tabcolsep}{3.6pt}
\begin{adjustbox}{max width=\linewidth}
\begin{tabular}{lr|ccccc|ccccc}
\toprule
 & & \multicolumn{5}{c|}{Baseline} & \multicolumn{5}{c}{$C^2Net${} (ours)} \\
Label & $n_{\text{test}}$ & P & R & F1 & $\kappa$ & AUC & P & R & F1 & $\kappa$ & AUC \\
\midrule
\multicolumn{12}{l}{\textit{ODIR-5K} (baseline: TA-DCL)}\\
Normal & 436 & {0.785} & {0.793} & {0.789} & {0.640} & {0.901} & {0.767} & \textbf{{0.856}} & \textbf{{0.809}} & \textbf{{0.660}} & \textbf{{0.912}} \\
DR & 256 & {0.741} & {0.717} & {0.729} & {0.620} & {0.917} & \textbf{{0.781}} & \textbf{{0.743}} & \textbf{{0.762}} & \textbf{{0.660}} & \textbf{{0.931}} \\
Glaucoma & 45 & {0.656} & {0.592} & {0.622} & {0.600} & {0.896} & \textbf{{0.714}} & \textbf{{0.619}} & \textbf{{0.663}} & \textbf{{0.640}} & \textbf{{0.918}} \\
Cataract & 46 & {0.911} & {0.877} & {0.894} & {0.880} & {0.982} & \textbf{{0.930}} & \textbf{{0.895}} & \textbf{{0.912}} & \textbf{{0.900}} & \textbf{{0.987}} \\
AMD & 41 & {0.658} & {0.610} & {0.633} & {0.600} & {0.913} & \textbf{{0.724}} & \textbf{{0.629}} & \textbf{{0.673}} & \textbf{{0.650}} & \textbf{{0.934}} \\
Hypertension & 27 & {0.489} & {0.400} & {0.440} & {0.410} & {0.862} & \textbf{{0.598}} & {0.384} & \textbf{{0.468}} & \textbf{{0.460}} & \textbf{{0.887}} \\
Myopia & 37 & {0.930} & {0.888} & {0.909} & {0.900} & {0.988} & \textbf{{0.939}} & \textbf{{0.905}} & \textbf{{0.922}} & \textbf{{0.910}} & \textbf{{0.991}} \\
Others & 178 & {0.462} & {0.516} & {0.488} & {0.270} & {0.806} & {0.409} & \textbf{{0.560}} & {0.473} & \textbf{{0.350}} & \textbf{{0.812}} \\
\cmidrule{1-12}
Macro & -- & 0.704 & 0.674 & 0.688 & 0.615 & {0.908} & 0.733 & 0.699 & 0.710 & 0.654 & {0.921} \\
\midrule
\multicolumn{12}{l}{\textit{MuReD} (baseline: VisionFM)}\\
Normal & 98 & {0.854} & {0.888} & {0.871} & {0.840} & {0.979} & \textbf{{0.860}} & \textbf{{0.959}} & \textbf{{0.907}} & \textbf{{0.880}} & \textbf{{0.985}} \\
DR & 99 & {0.830} & {0.792} & {0.811} & {0.770} & {0.948} & \textbf{{0.881}} & \textbf{{0.839}} & \textbf{{0.859}} & \textbf{{0.820}} & \textbf{{0.962}} \\
Media Haze & 34 & {0.791} & {0.668} & {0.724} & {0.700} & {0.931} & \textbf{{0.849}} & \textbf{{0.760}} & \textbf{{0.802}} & \textbf{{0.790}} & \textbf{{0.951}} \\
ODC & 52 & {0.706} & {0.614} & {0.657} & {0.610} & {0.893} & \textbf{{0.780}} & \textbf{{0.668}} & \textbf{{0.720}} & \textbf{{0.690}} & \textbf{{0.917}} \\
Tessellation & 31 & {0.850} & {0.812} & {0.831} & {0.800} & {0.969} & \textbf{{0.878}} & \textbf{{0.873}} & \textbf{{0.875}} & \textbf{{0.860}} & \textbf{{0.978}} \\
AMD & 32 & {0.690} & {0.516} & {0.590} & {0.570} & {0.905} & \textbf{{0.763}} & \textbf{{0.644}} & \textbf{{0.698}} & \textbf{{0.690}} & \textbf{{0.932}} \\
Drusen & 32 & {0.616} & {0.437} & {0.511} & {0.500} & {0.874} & {0.594} & \textbf{{0.646}} & \textbf{{0.619}} & \textbf{{0.590}} & \textbf{{0.904}} \\
Others & 160 & {0.798} & {0.903} & {0.847} & {0.710} & {0.932} & {0.792} & \textbf{{0.936}} & \textbf{{0.858}} & \textbf{{0.750}} & \textbf{{0.941}} \\
\cmidrule{1-12}
Macro & -- & 0.767 & 0.704 & 0.730 & 0.688 & {0.929} & 0.800 & 0.791 & 0.792 & 0.759 & {0.946} \\
\bottomrule
\end{tabular}
\end{adjustbox}
\end{table*}

\subsection{Statistical Significance Analysis}
\label{sec:statistics}
Beyond the seed-level standard deviations in Table~\ref{tab:comparison}, we assess the
differences between $C^2Net${} and the strongest baselines with a paired bootstrap
test~\cite{tibshirani1993introduction}. Test images are resampled with replacement
1,000 times, and AF1 and AK are recomputed for both methods on each resample
using the same images. \cref{tab:sig} reports the mean difference, its 95\%
confidence interval, and the two-sided $p$-value. All improvements are
significant at $p<0.01$, and none of the confidence intervals includes zero.

\begin{table}[!t]
\centering
\caption{Paired Bootstrap Comparison (1,000 Resamples).}
\label{tab:sig}
\footnotesize
\setlength{\tabcolsep}{2.6pt}
\resizebox{\linewidth}{!}{
\begin{tabular}{llccc}
\toprule
Dataset & vs. & $\Delta$AF1 [95\% CI] & $\Delta$AK [95\% CI] & $p$ (AF1) \\
\midrule
\multirow{2}{*}{ODIR-5K} & TA-DCL  & +0.022 {[.008, .036]} & +0.039 {[.022, .056]} & {0.003} \\
                         & C-Tran  & +0.059 {[.043, .075]} & +0.057 {[.039, .075]} & {$<$0.001} \\
\midrule
\multirow{2}{*}{MuReD}   & VisionFM & +0.062 {[.036, .088]} & +0.071 {[.043, .099]} & {$<$0.001} \\
                         & RETFound & +0.067 {[.040, .094]} & +0.075 {[.046, .104]} & {$<$0.001} \\
\bottomrule
\end{tabular}
}
\end{table}

\subsection{Qualitative Comparison}
\label{sec:qual}

\begin{figure*}[!t]
    \centering
    \includegraphics[width=0.85\linewidth]{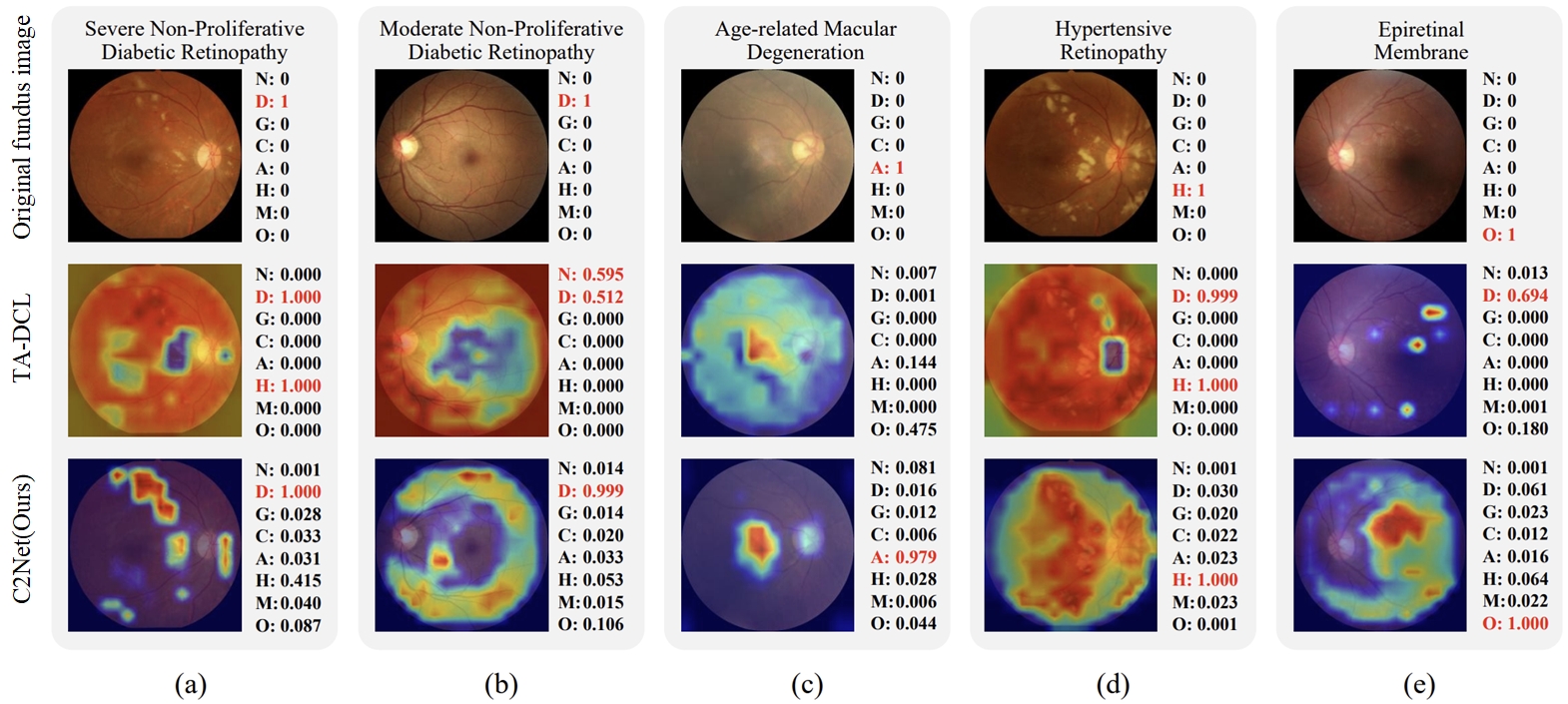}
    \caption{Qualitative comparison on ODIR-5K. Columns show five
representative cases; rows show original images with
ground-truth labels, baseline results, and $C^2Net$ results,
respectively. Prediction rows include Score-CAM maps and
label probabilities. Red entries mark positive reference
labels or assigned predictions.
N: normal; D: diabetic retinopathy; G: glaucoma;
C: cataract; A: age-related macular degeneration;
H: hypertensive retinopathy; M: myopia; O: other diseases.
    }
    \label{fig:visualize}
\end{figure*}

Fig.~\ref{fig:visualize} compares $C^2Net$ with the strongest
competing baseline on ODIR-5K using Score-CAM~\cite{wang2020score}
and diagnostic probabilities. The examples illustrate improved
disease discrimination and more coherent label assignments.

In Fig.~\ref{fig:visualize}(a,d), $C^2Net$ removes additional
disease predictions while retaining the annotated diagnoses.
For the hypertensive retinopathy case, it reduces the incorrect
D probability from 0.999 to 0.030 while maintaining the H
probability at 1.000. In Fig.~\ref{fig:visualize}(b), it resolves
the baseline's simultaneous normal and diabetic retinopathy
predictions, reducing the N probability from 0.595 to 0.014
and increasing D from 0.512 to 0.999.
It also recovers the missed AMD diagnosis in
Fig.~\ref{fig:visualize}(c) and corrects the erroneous D
prediction to the annotated O category in
Fig.~\ref{fig:visualize}(e).

The Score-CAM maps show more selective activation in
Fig.~\ref{fig:visualize}(a) and a more continuous central
retinal response in Fig.~\ref{fig:visualize}(e).
These spatial response patterns, together with the improved
diagnostic probabilities, highlight the effectiveness of
$C^2Net$ in distinguishing disease categories and producing
coherent predictions in the illustrated cases.
Across the illustrated cases, $C^2Net$ matches the reference
label sets, highlighting its ability to reduce additional,
missed, and contradictory predictions.

\begin{figure}[!t]
\centering
\includegraphics[width=\linewidth]{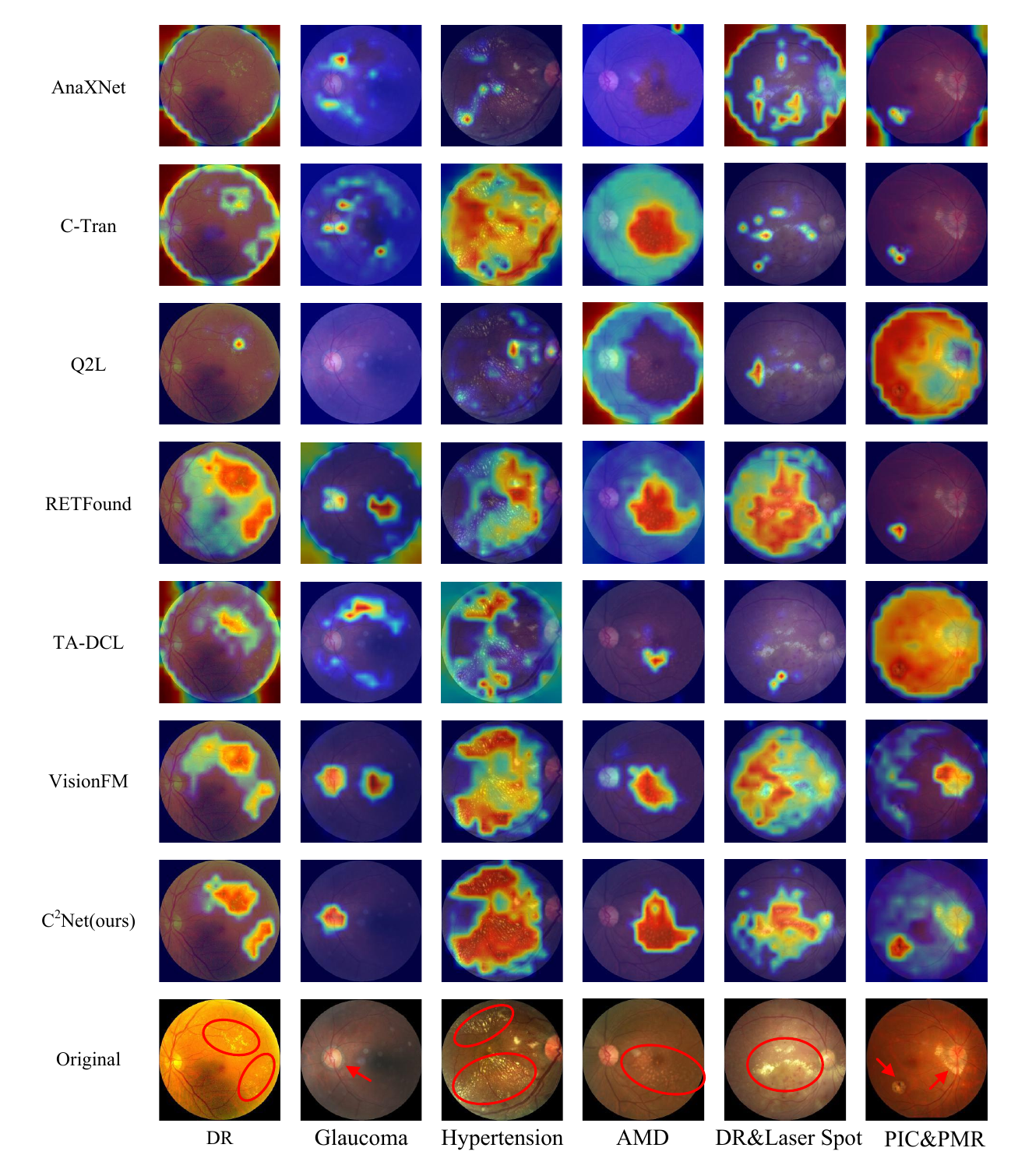}
\caption{Score-CAM comparison between $C^2Net${} and AnaXNet~\cite{agu2021anaxnet},
C-Tran~\cite{lanchantin2021general}, Q2L~\cite{liu2021query2label},
RETFound~\cite{zhou2023foundation}, TA-DCL~\cite{zhang2023triplet}, and
VisionFM~\cite{qiu2024visionfm} on single-disease (DR, Glaucoma, Hypertension,
AMD) and multi-disease (DR\&Laser Spot, PIC\&PMR) cases. The bottom row shows the
original images, with lesion regions marked by red ellipses or arrows.
PIC: punctate inner choroidopathy; PMR: peripapillary myopic atrophy.}
\label{fig:cam_all}
\end{figure}

\textbf{Comparison with additional baselines.}
\cref{fig:cam_all} extends this comparison to all six compared methods on six
representative cases, including single-disease cases (DR, glaucoma,
hypertensive retinopathy, AMD) and multi-label cases (DR with laser spots, and
punctate inner choroidopathy with peripapillary myopic atrophy, PIC\&PMR). The
last row shows the original images with lesion regions annotated by red
ellipses or arrows. All maps are computed with Score-CAM~\cite{wang2020score}
for the predicted reference label.

Several patterns are visible. First, AnaXNet~\cite{agu2021anaxnet},
C-Tran~\cite{lanchantin2021general}, Q2L~\cite{liu2021query2label}, and
TA-DCL~\cite{zhang2023triplet} frequently respond to the dark border outside the
fundus field or spread activation over the whole retina (\eg, Q2L and TA-DCL on
PIC\&PMR), indicating reliance on non-pathological cues. Second, the
foundation models RETFound~\cite{zhou2023foundation} and
VisionFM~\cite{qiu2024visionfm} produce more anatomically plausible maps but
are often less selective. For glaucoma, for example, both activate the optic
disc and an additional macular region, whereas $C^2Net${} concentrates on the optic
disc and cup. Third, for DR, hypertensive retinopathy, and AMD, the $C^2Net${}
response covers the annotated exudate and macular regions more completely.
For the multi-label PIC\&PMR case, it highlights both the inferotemporal
chorioretinal lesion and the peripapillary atrophy marked by the two arrows,
whereas most baselines capture at most one of them. These observations are
consistent with the higher recall of $C^2Net${} in Table~\ref{tab:comparison}.

\begin{figure}[!t]
\centering
\includegraphics[width=\linewidth]{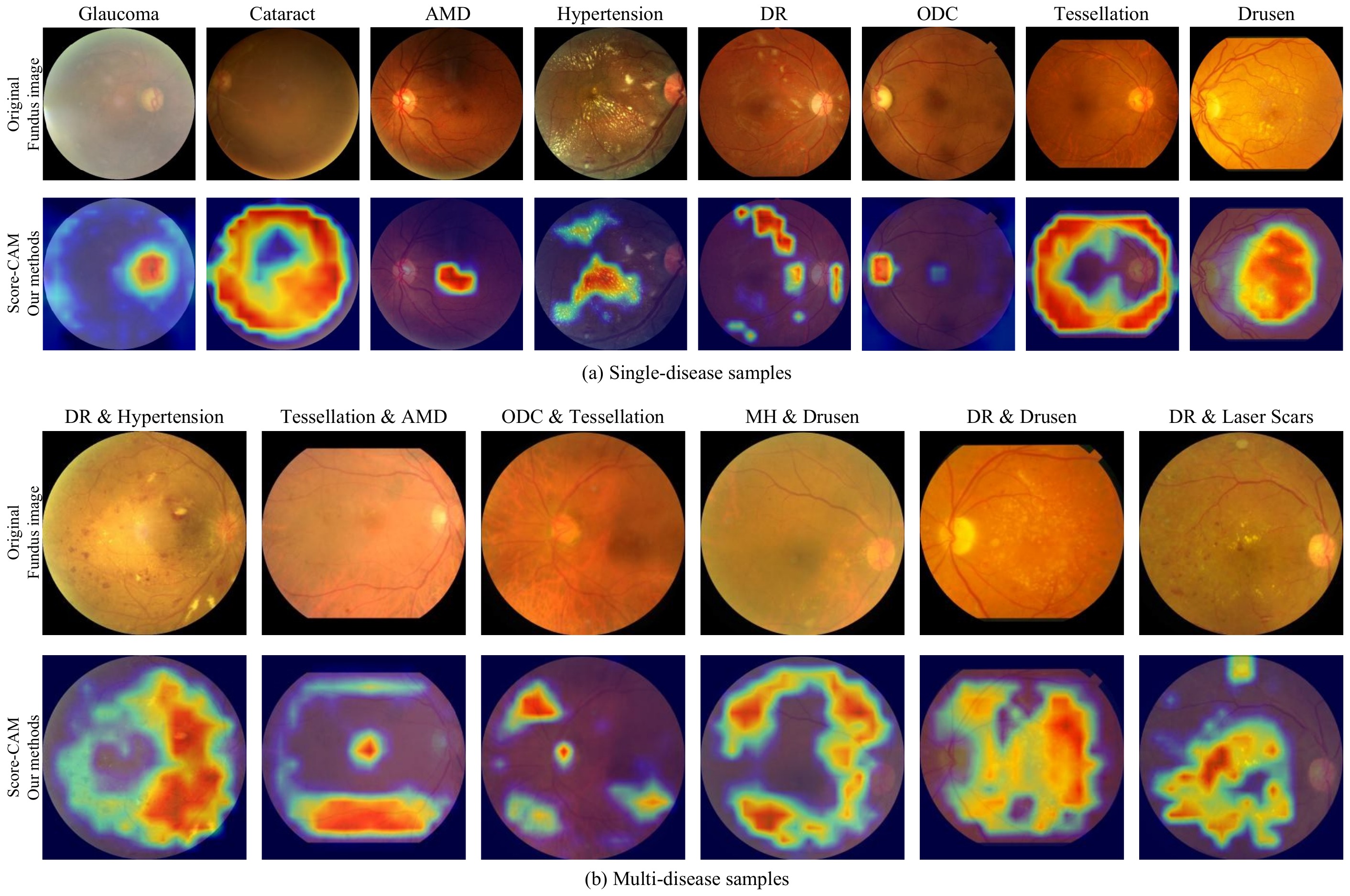}
\caption{Score-CAM visualizations of $C^2Net${} on (a) single-disease and (b) multi-disease samples from ODIR-5K and MuReD. ODC: optic disc cupping; MH: media haze.}
\label{fig:cam_single_multi}
\end{figure}

\textbf{Additional single- and multi-disease cases.}
\cref{fig:cam_single_multi} shows additional $C^2Net${} visualizations on ODIR-5K
and MuReD. In single-disease cases (top), activation is focused on the
diagnostically relevant structures, such as the optic disc and cup for glaucoma
and ODC, the lens-opacity-induced global haze for cataract, and the macula for
AMD. In multi-disease cases (bottom), the maps cover several spatially separated
regions associated with different labels, for instance the exudates and the
tessellated background in ``DR \& Hypertension'' and ``Tessellation \& AMD''.
This behavior is consistent with the shared ViT encoder's ability to aggregate
evidence from distant retinal regions (Section~\ref{sec:architecture}).

\subsection{Ablation Studies}
\label{sec:ablation}

We conduct ablation studies on ODIR-5K to examine demographic
auxiliary supervision, alternative learning objectives, and
diagnostic consistency regularization. These analyses distinguish
the effects of individual components from the performance
of the complete framework.

\begin{table}[!t]

        \centering
    \footnotesize
    \setlength{\tabcolsep}{0.5pt}
        
        \caption{Ablation of Demographic Auxiliary Tasks and Learning
Objectives on ODIR-5K.}
        \label{tab:ablation1}
        
        \resizebox{\linewidth}{!}{
\begin{tabular}{cccccc}
        \toprule
        \textbf{Methods} & \textbf{AP} & \textbf{AR} & \textbf{AF1} & \textbf{AK} & \textbf{ACC} \\
        \midrule
        w/o GP\&AP & $0.689_{\pm.007}$ & $0.668_{\pm.008}$ & $0.674_{\pm.007}$ & $0.614_{\pm.008}$ & $0.615_{\pm.007}$ \\
        with GP    & $0.712_{\pm.006}$ & $0.642_{\pm.007}$ & $0.666_{\pm.006}$ & $0.610_{\pm.007}$ & $0.641_{\pm.006}$ \\
        with AP    & $\textbf{0.736}_{\pm.006}$ & $0.676_{\pm.007}$ & $0.700_{\pm.005}$ & $0.644_{\pm.006}$ & $\textbf{0.646}_{\pm.006}$ \\
        with GP\&AP & $0.733_{\pm.005}$ & $\textbf{0.699}_{\pm.006}$ & $\textbf{0.710}_{\pm.004}$ & $\textbf{0.654}_{\pm.005}$ & $0.645_{\pm.005}$ \\
        \midrule
        SupCon\cite{khosla2020supervised} & $0.701_{\pm.007}$ & $0.658_{\pm.008}$ & $0.679_{\pm.007}$ & $0.621_{\pm.007}$ & $0.628_{\pm.007}$ \\
        Focal\cite{lin2017focal}          & $0.715_{\pm.006}$ & $0.671_{\pm.007}$ & $0.692_{\pm.006}$ & $0.633_{\pm.006}$ & $0.637_{\pm.006}$ \\
        Ours (full) & $\textbf{0.733}_{\pm.004}$ & $\textbf{0.699}_{\pm.004}$ & $\textbf{0.710}_{\pm.003}$ & $\textbf{0.654}_{\pm.004}$ & $\textbf{0.645}_{\pm.003}$ \\
        \bottomrule
        \end{tabular}
}
    \end{table}

\subsubsection{Effect of Demographic Auxiliary Tasks}

The upper block of Table~\ref{tab:ablation1} compares four
configurations: disease diagnosis alone, disease diagnosis with
gender prediction (GP), disease diagnosis with age estimation,
and disease diagnosis with both auxiliary tasks. In the table,
``with AP'' denotes the age-estimation task, whereas AP in the
metric columns denotes macro-averaged precision.
Adding age estimation improves all five reported mean metrics
relative to the configuration without demographic tasks.
In particular, AF1 increases from 0.674 to 0.700 and AK from
0.614 to 0.644. This configuration also achieves the highest
AP and ACC among the four task configurations, at 0.736 and
0.646, respectively. These results indicate that age-related
auxiliary supervision is useful for disease classification
under the evaluated setting.
Gender prediction alone produces a different pattern.
AP increases from 0.689 to 0.712 and ACC from 0.615 to 0.641,
but AR decreases from 0.668 to 0.642. Consequently, AF1
declines from 0.674 to 0.666, and AK decreases from 0.614
to 0.610. Additional demographic supervision therefore does
not uniformly improve all aspects of classification.
Combining both auxiliary tasks yields the highest AR, AF1,
and AK among the four configurations, reaching 0.699, 0.710,
and 0.654, respectively. Compared with disease diagnosis alone,
this corresponds to gains of 3.1 percentage points in AR,
3.6 points in AF1, and 4.0 points in AK. Relative to age
estimation alone, the combined configuration increases AR
by 2.3 points and AF1 by 1.0 point, while AP and ACC decrease
slightly by 0.3 and 0.1 points. These results highlight the complementary benefits of jointly learning age and gender prediction, with the combined supervision
yielding the highest AF1 and AK among the evaluated task
configurations and a more favorable balance between precision
and recall.

\subsubsection{Comparison of Learning Objectives}

The lower block of Table~\ref{tab:ablation1} compares the
complete formulation with the SupCon~\cite{khosla2020supervised}
and Focal~\cite{lin2017focal} variants. The full model achieves
an AF1 of 0.710, compared with 0.679 for SupCon and 0.692
for Focal, corresponding to improvements of 3.1 and 1.8
percentage points, respectively.
The gains extend to both precision and recall. Compared with
SupCon, the full model improves AP from 0.701 to 0.733
and AR from 0.658 to 0.699. Relative to Focal, AP increases
from 0.715 to 0.733 and AR from 0.671 to 0.699.
AK and ACC are also higher for the complete formulation.
These results demonstrate the effectiveness of the proposed
learning configuration, which consistently outperforms the
evaluated SupCon and Focal variants across all five metrics.
The simultaneous improvements in precision and recall,
together with higher AF1 and AK, highlight its advantage
in multi-label disease recognition.

\subsubsection{Effect of Diagnostic Consistency Regularization}
\label{sec:consistency_analysis}

Table~\ref{tab:ablation3} evaluates four configurations:
without either consistency term, with CS only, with DC only,
and with both DC and CS. Here, DC denotes Default
Classification and CS denotes Conflict Suppression.

\textbf{Individual effects.}
Adding DC increases AP from 0.718 to 0.749 and AF1 from
0.663 to 0.688, corresponding to gains of 3.1 and 2.5
percentage points. The DC-only configuration achieves
the highest AP and ACC in this ablation, with values of
0.749 and 0.646.
CS produces a different trade-off. AR increases from 0.625
to 0.667, while AP decreases from 0.718 to 0.711.
Despite this precision decrease, AF1 improves from 0.663
to 0.684 and AK from 0.606 to 0.627. Thus, the CS-only
configuration favors higher recall, whereas DC alone yields
higher precision.

\textbf{Combined effects.}
Using DC and CS together achieves the highest AR, AF1,
and AK in this ablation, with values of 0.676, 0.696,
and 0.639, respectively. Relative to the configuration
without either term, AF1 improves by 3.3 percentage points
and AK by 3.3 points.
The combined configuration does not achieve the highest
precision or accuracy: its AP of 0.722 and ACC of 0.645
are below the DC-only values. Nevertheless, its higher AF1
shows that the improvement in recall produces a more
favorable aggregate precision--recall outcome. The results
therefore support the complementary effects of DC and CS,
while also revealing a trade-off between precision and recall.

\textbf{Analysis of prediction failures and conflicts.}
Beyond aggregate metrics, the case-level analysis of
992 test samples reports a reduction in classification
failures from 32 to 1 with DC, corresponding to a 96.9\%
relative reduction. The number of contradictory predictions
decreases from 8 to 5 with CS, corresponding to a 37.5\%
relative reduction.
These counts provide additional evidence concerning the
specific output behaviors targeted by the consistency
objectives. They complement the classification metrics,
while the remaining failure and conflict cases indicate
that the regularizers reduce, rather than eliminate,
these undesirable predictions.

\begin{table}[!t]

        \centering
    \footnotesize
    \setlength{\tabcolsep}{0.5pt}
        
        \caption{Ablation of Default Classification (DC) and Conflict
Suppression (CS) on ODIR-5K.}
        \label{tab:ablation3}

        \resizebox{\linewidth}{!}{
\begin{tabular}{cccccc}
        \toprule
        \textbf{Methods} & \textbf{AP} & \textbf{AR} & \textbf{AF1} & \textbf{AK} & \textbf{ACC} \\
        \midrule
        w/o DC\&CS & $0.718_{\pm.007}$ & $0.625_{\pm.008}$ & $0.663_{\pm.007}$ & $0.606_{\pm.008}$ & $0.638_{\pm.007}$ \\
        with CS    & $0.711_{\pm.006}$ & $0.667_{\pm.007}$ & $0.684_{\pm.006}$ & $0.627_{\pm.007}$ & $0.634_{\pm.006}$ \\
        with DC    & $\textbf{0.749}_{\pm.006}$ & $0.648_{\pm.007}$ & $0.688_{\pm.006}$ & $0.632_{\pm.006}$ & $\textbf{0.646}_{\pm.006}$ \\
        with DC\&CS & $0.722_{\pm.005}$ & $\textbf{0.676}_{\pm.005}$ & $\textbf{0.696}_{\pm.004}$ & $\textbf{0.639}_{\pm.005}$ & $0.645_{\pm.004}$ \\
        \bottomrule
        \end{tabular}
}
    \end{table}

\cref{tab:counts} reports the failure and conflict counts for all four
configurations on ODIR-5K and MuReD. On both datasets, DC almost eliminates empty
predictions and CS reduces normal--disease conflicts. The two effects are
largely independent: DC barely changes the number of conflicts, and CS barely
changes the number of empty predictions, which supports treating them as
complementary terms.

\begin{table}[!t]
\centering
\caption{Number of Test Images With an Empty Prediction Set (Fail.) or a
Simultaneous Normal and Disease Prediction (Conf.).}
\label{tab:counts}
\footnotesize
\setlength{\tabcolsep}{5pt}
\begin{adjustbox}{max width=\linewidth}
\begin{tabular}{lcccc}
\toprule
 & \multicolumn{2}{c}{ODIR-5K (992)} & \multicolumn{2}{c}{MuReD (444)} \\
\cmidrule(lr){2-3}\cmidrule(lr){4-5}
Config. & Fail. & Conf. & Fail. & Conf. \\
\midrule
w/o DC\&CS  & 32 & 8 & {19} & {11} \\
with CS     & {31} & 5 & {18} & {6} \\
with DC     & 1 & {8} & {2} & {11} \\
with DC\&CS & 1 & 5 & {2} & {6} \\
\bottomrule
\end{tabular}
\end{adjustbox}
\end{table}

\subsection{Feature Selection and Processing for Contrastive Learning}
\label{sec:mcl}
The ViT encoder outputs a CLS token and 256 patch embeddings. We compare three
feature choices for $c_i$, namely the CLS token (CLS), the mean of the patch
embeddings (MEAN), and their concatenation (Concat), combined with three
processing options: no processing (Identity), a linear projection (Linear),
and a two-layer MLP projection (MLP). As shown in \cref{tab:feat}, applying the
contrastive loss directly to the un-projected CLS token gives the best AF1 and AK.
Unlike self-supervised contrastive learning, in which a projection head
protects the backbone representation from augmentation-invariance
constraints, our objective is label-driven and is intended to shape the same
CLS representation consumed by the disease head. A projection head would
partially decouple the two, which is consistent with the lower scores of the
Linear and MLP variants on CLS.

\begin{table}[!t]
\centering
\caption{Feature Selection and Processing for Multi-Label Contrastive Learning
on ODIR-5K (AF1 / AK).}
\label{tab:feat}
\footnotesize
\setlength{\tabcolsep}{5pt}
\begin{tabular*}{\linewidth}{@{\extracolsep{\fill}}lccc@{}}
\toprule
Processing & CLS & MEAN & Concat \\
\midrule
Identity & \textbf{0.710} / \textbf{0.654} & 0.691 / 0.632 & 0.687 / 0.624 \\
Linear   & 0.675 / 0.614 & 0.703 / 0.643 & 0.689 / 0.628 \\
MLP      & 0.671 / 0.614 & 0.680 / 0.619 & 0.668 / 0.604 \\
\bottomrule
\end{tabular*}
\end{table}

\subsection{Component Ablation on MuReD}
\label{sec:mured_ablation}
Tables~\ref{tab:ablation1} and~\ref{tab:ablation3} present ablations on ODIR-5K. \cref{tab:abl_mured}
repeats the component ablation on MuReD by removing one component at a time
from the full model. Replacing the multi-label focal loss with BCE causes the
largest drop in AR ({$-$5.3} points), confirming that label-wise
re-weighting is the main source of the recall gain observed in
Table~\ref{tab:comparison}. Removing the contrastive loss reduces AF1 by
{2.6} points. Removing both consistency terms reduces AF1 by {1.9} points;
removing DC mainly lowers precision ({$-$1.9} AP points), whereas removing CS
mainly lowers recall ({$-$2.2} AR points), consistent with the precision--recall
trade-off on ODIR-5K (Table~\ref{tab:ablation3}).

\begin{table}[!t]
\centering
\caption{Component Ablation on MuReD (Mean $\pm$ Std over Three Seeds).
$C^2Net${} rows are taken from Table~\ref{tab:comparison}.}
\label{tab:abl_mured}
\footnotesize
\setlength{\tabcolsep}{2.2pt}
\resizebox{\linewidth}{!}{%
\begin{tabular}{lccccc}
\toprule
Variant & AP & AR & AF1 & AK & ACC \\
\midrule
w/o MCL       & {0.786}\pmstd{006} & {0.752}\pmstd{007} & {0.766}\pmstd{006} & {0.729}\pmstd{006} & {0.671}\pmstd{006} \\
w/o MF (BCE)  & {0.803}\pmstd{005} & {0.738}\pmstd{008} & {0.765}\pmstd{006} & {0.731}\pmstd{006} & {0.679}\pmstd{005} \\
w/o DC        & {0.781}\pmstd{005} & {0.786}\pmstd{006} & {0.781}\pmstd{005} & {0.747}\pmstd{005} & {0.680}\pmstd{005} \\
w/o CS        & {\textbf{0.807}}\pmstd{005} & {0.769}\pmstd{006} & {0.785}\pmstd{005} & {0.751}\pmstd{005} & {0.687}\pmstd{004} \\
w/o DC\&CS    & {0.792}\pmstd{006} & {0.761}\pmstd{007} & {0.773}\pmstd{006} & {0.738}\pmstd{006} & {0.676}\pmstd{005} \\
\midrule
$C^2Net${} (full) & 0.800\pmstd{003} & \textbf{0.791}\pmstd{005} & \textbf{0.792}\pmstd{004} & \textbf{0.759}\pmstd{004} & \textbf{0.689}\pmstd{003} \\
\bottomrule
\end{tabular}%
}
\end{table}

\subsection{Generality Across Backbones}
\label{sec:backbones}
To examine whether the gains depend on the ViT-B/16 backbone, we apply the
$C^2Net${} objectives to other encoders on ODIR-5K (\cref{tab:backbone}).
``Plain'' denotes fine-tuning the encoder with a linear head and BCE loss.
$C^2Net${} improves AF1 by {3.5}--{7.0} points and AK by {3.0}--{7.4}
points across convolutional and transformer backbones and across supervised
(ImageNet-21K) and self-supervised (DINOv2~\cite{oquab2023dinov2})
pre-training. ACC is not uniformly improved, consistent with the observation in
Section~\ref{sec:comparison} that exact-match accuracy and macro-averaged metrics can move
differently.

\begin{table}[!t]
\centering
\caption{Plain Fine-Tuning vs.\ $C^2Net${} With Different Backbones on ODIR-5K.}
\label{tab:backbone}
\footnotesize
\setlength{\tabcolsep}{2.8pt}
\begin{adjustbox}{max width=\linewidth}
\begin{tabular}{llccccc}
\toprule
Backbone & Method & AP & AR & AF1 & AK & ACC \\
\midrule
\multirow{2}{*}{ResNet-50~\cite{he2016deep}} & Plain & 0.738 & 0.608 & 0.659 & 0.606 & 0.645 \\
 & $C^2Net$ & {0.729} & {0.676} & {0.694} & {0.636} & {0.640} \\
\midrule
\multirow{2}{*}{ViT-S/16} & Plain & 0.721 & 0.607 & 0.649 & 0.591 & 0.645 \\
 & $C^2Net$ & {0.722} & {0.684} & {0.698} & {0.639} & {0.637} \\
\midrule
\multirow{2}{*}{ViT-B/16} & Plain & 0.713 & 0.612 & 0.651 & 0.596 & 0.660 \\
 & $C^2Net$ & 0.733 & 0.699 & 0.710 & 0.654 & 0.645 \\
\midrule
\multirow{2}{*}{ViT-L/16} & Plain & 0.712 & 0.604 & 0.643 & 0.583 & 0.627 \\
 & $C^2Net$ & {0.738} & {0.702} & {0.713} & {0.657} & {0.651} \\
\midrule
\multirow{2}{*}{DINOv2-B/14} & Plain & 0.754 & 0.617 & 0.667 & 0.613 & 0.669 \\
 & $C^2Net$ & {0.751} & {0.705} & {0.719} & {0.664} & {0.663} \\
\bottomrule
\end{tabular}
\end{adjustbox}
\end{table}

\subsection{Performance of the Auxiliary Tasks}
\label{sec:auxiliary_performance}
Although age and gender are used only as auxiliary targets, it is informative to
verify that the shared encoder actually learns them. \cref{tab:aux} compares the
auxiliary heads of $C^2Net${} with single-task demographic models trained on the same
ODIR-5K split. Both tasks are learned well above chance. Their performance is
slightly lower than that of the dedicated single-task models, as expected given
the small weights $\beta_1,\beta_2$: the auxiliary tasks shape the representation
without competing strongly with the disease objective.

\begin{table}[!t]
\centering
\caption{Demographic Prediction on the ODIR-5K Test Set.}
\label{tab:aux}
\footnotesize
\setlength{\tabcolsep}{4pt}
\resizebox{\linewidth}{!}{
\begin{tabular}{lcccc}
\toprule
 & \multicolumn{2}{c}{Gender} & \multicolumn{2}{c}{Age} \\
\cmidrule(lr){2-3}\cmidrule(lr){4-5}
Model & ACC $\uparrow$ & AUC $\uparrow$ & MAE (yr) $\downarrow$ & Pearson $r$ $\uparrow$ \\
\midrule
Single-task & {0.781}\pmstd{006} & {0.856}\pmstd{005} & {6.58}{\scriptsize$\pm${0.11}} & {0.74}{\scriptsize$\pm${.01}} \\
$C^2Net${} (aux.\ heads) & {0.769}\pmstd{007} & {0.847}\pmstd{006} & {6.83}{\scriptsize$\pm${0.14}} & {0.72}{\scriptsize$\pm${.01}} \\
\bottomrule
\end{tabular}
}
\end{table}

\subsection{Demographic Subgroup Analysis}
\label{sec:subgroups}
Because demographic information enters training only as an auxiliary target,
a natural question is whether the gains are concentrated in particular
demographic groups. \cref{tab:subgroup} stratifies the ODIR-5K test set by
gender and age. The improvement from demographic supervision is similar for male
and female patients ({+3.6} AF1 points each) and is present in all age groups,
with the largest gain in patients aged 65 or older ({+4.1} points), where
age-related conditions such as AMD and cataract are most prevalent.
$C^2Net${} therefore does not trade performance in one group for gains in another.

\begin{table}[!t]
\centering
\caption{AF1 / AK by Demographic Subgroup on the ODIR-5K Test Set.
``w/o Demo.'' is the ``w/o GP\&AP'' configuration of Table~\ref{tab:ablation1}.}
\label{tab:subgroup}
\footnotesize
\setlength{\tabcolsep}{3.5pt}
\begin{adjustbox}{max width=\linewidth}
\begin{tabular}{llccc}
\toprule
Group & & $n$ & w/o Demo. & $C^2Net${} \\
\midrule
\multirow{2}{*}{Gender} & Male   & {532} & {0.677} / {0.617} & {0.713} / {0.657} \\
                        & Female & {460} & {0.670} / {0.610} & {0.706} / {0.650} \\
\midrule
\multirow{3}{*}{Age} & $<$50   & {214} & {0.652} / {0.596} & {0.688} / {0.632} \\
                     & 50--64  & {486} & {0.681} / {0.621} & {0.716} / {0.660} \\
                     & $\ge$65 & {292} & {0.668} / {0.607} & {0.709} / {0.651} \\
\midrule
All & & 992 & 0.674 / 0.614 & 0.710 / 0.654 \\
\bottomrule
\end{tabular}
\end{adjustbox}
\end{table}

\subsection{Focal-Loss Hyperparameter Search}
\label{sec:focal}
\begin{figure}[!t]
\centering
\includegraphics[width=0.95\linewidth]{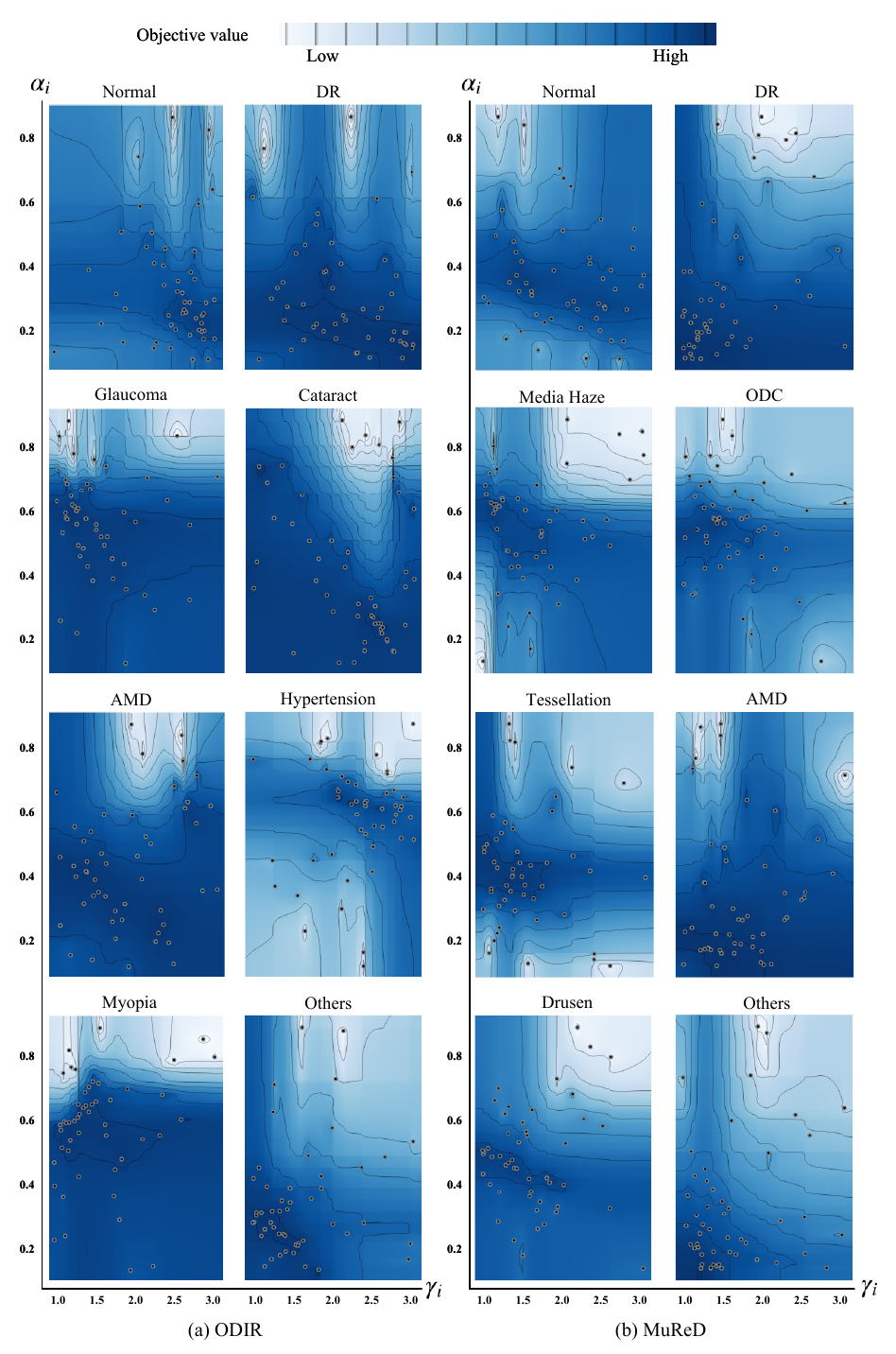}
\caption{Optuna contour plots of the label-specific focal-loss parameters
$\alpha_j$ (vertical axis) and $\gamma_j$ (horizontal axis) on (a) ODIR-5K and
(b) MuReD. Darker regions correspond to higher objective values, and dots are
sampled trials. TPE concentrates its trials in the high-objective regions.}
\label{fig:contour}
\end{figure}

The label-specific balance factor $\alpha_j$ and focusing parameter $\gamma_j$
are tuned with Optuna~\cite{akiba2019optuna} using the Tree-structured Parzen
Estimator (TPE)~\cite{bergstra2011tpe}. All labels are initialized with the
standard values $\alpha_j=0.25$ and $\gamma_j=2$~\cite{lin2017focal}.
The search space is $\alpha_j\in[0.1,0.9]$ and $\gamma_j\in[1.0,3.0]$.
{For each label, $(\alpha_j,\gamma_j)$ is searched for 60 trials while the
parameters of the other labels are kept at their current best values; the
objective is the validation F1 score of label $j$.}
The frequency weights $w_j$ are not searched; they are computed from the
training split. \cref{fig:contour} visualizes the search, and \cref{tab:focal}
lists the selected values.

\begin{table}[!t]
\centering
\caption{Selected Parameters of the Multi-Label Focal Loss.}
\label{tab:focal}
\footnotesize
\setlength{\tabcolsep}{5pt}
\begin{adjustbox}{max width=\linewidth}
\begin{tabular}{llrrr}
\toprule
Dataset & Label & $w_j$ & $\alpha_j$ & $\gamma_j$ \\
\midrule
\multirow{8}{*}{ODIR-5K}
 & Normal       &  1.44 & 0.260 & 2.618 \\
 & DR           &  3.18 & 0.216 & 2.032 \\
 & Glaucoma     & 22.56 & 0.615 & 1.225 \\
 & Cataract     & 22.43 & 0.745 & 1.079 \\
 & AMD          & 25.48 & 0.215 & 2.259 \\
 & Hypertension & 37.41 & 0.642 & 2.240 \\
 & Myopia       & 27.61 & 0.599 & 1.130 \\
 & Others       &  4.99 & 0.236 & 1.265 \\
\midrule
\multirow{8}{*}{MuReD}
 & Normal       &  3.466 & 0.371 & 1.430 \\
 & DR           &  3.455 & 0.145 & 1.080 \\
 & Media Haze   & 12.067 & 0.588 & 1.122 \\
 & ODC          &  7.360 & 0.564 & 1.471 \\
 & Tessellation & 13.112 & 0.355 & 1.337 \\
 & AMD          & 13.000 & 0.140 & 1.620 \\
 & Drusen       & 12.569 & 0.387 & 1.836 \\
 & Others       &  1.722 & 0.101 & 1.211 \\
\bottomrule
\end{tabular}
\end{adjustbox}
\end{table}

Three patterns emerge from \cref{fig:contour} and \cref{tab:focal}.
(i)~Large balance factors ($\alpha_j>0.75$) lead to low objective values for
almost all labels (light regions at the top of each panel). Since $w_j$ already
up-weights positives by the negative-to-positive ratio, a large $\alpha_j$
over-compensates and produces many false positives.
(ii)~For frequent labels with small $w_j$ (ODIR Normal/DR/Others, MuReD
DR/Others), the optimum lies at small $\alpha_j\in[0.10,0.26]$, whereas several
rare labels (Glaucoma, Cataract, Hypertension, Myopia, Media Haze, ODC) prefer
$\alpha_j\in[0.56,0.75]$. AMD on both datasets is an exception: it is rare but
favors a small $\alpha_j$, suggesting that its large frequency weight
($w_j\approx13$--$25$) is already sufficient.
(iii)~Visually distinctive conditions with relatively easy positives, such as
cataract and myopia, favor weak focusing ($\gamma_j\approx1.1$), whereas
labels with subtle or heterogeneous lesions, such as Normal, DR, AMD, and
hypertensive retinopathy on ODIR-5K, favor stronger focusing
($\gamma_j>2$). These findings support the use of label-specific rather than
shared focal parameters. A single shared setting
$(\alpha,\gamma)=(0.25,2)$ reduces AF1 on ODIR-5K from 0.710 to
{0.697} and on MuReD from 0.792 to {0.774}.

\subsection{Learned Consistency vs. Post-hoc Rules}
\label{sec:posthoc}
A simpler alternative is to enforce consistency after training with fixed
rules: assign ``Other'' when no label exceeds $\tau$, and keep only the more
probable side when ``Normal'' and a disease are predicted together.
\cref{tab:posthoc} compares this strategy with DC\&CS under the setting of
Table~\ref{tab:ablation3}. The rules remove all failures and conflicts by construction but
improve AF1 by only {0.5} points, because they relabel the outputs without
changing the underlying probabilities; the many uncertain predictions that do
not reach the decision boundary are left unchanged. Training with DC\&CS improves
AF1 by 3.3 points because the regularizers reshape the probability vectors of
all training images, which also affects the samples that are not empty or
conflicting at test time. The two strategies are complementary: applying the
rules to the DC\&CS model removes the few remaining inconsistent cases with a
small additional gain. Unless otherwise stated, results are reported without post-hoc rules to isolate the effect of training.

\begin{table}[!t]
\centering
\caption{Learned (DC\&CS) vs.\ Post-Hoc Rule-Based Consistency on ODIR-5K.}
\label{tab:posthoc}
\footnotesize
\setlength{\tabcolsep}{3.5pt}
\begin{adjustbox}{max width=\linewidth}
\begin{tabular}{lcccc}
\toprule
Config. & AF1 & AK & Fail. & Conf. \\
\midrule
w/o DC\&CS                & 0.663 & 0.606 & 32 & 8 \\
w/o DC\&CS + rules        & {0.668} & {0.610} & 0 & 0 \\
with DC\&CS               & 0.696 & 0.639 & 1 & 5 \\
with DC\&CS + rules       & {0.697} & {0.640} & 0 & 0 \\
\bottomrule
\end{tabular}
\end{adjustbox}
\end{table}

\subsection{Parameter Sensitivity}
\label{sec:sensitivity}

\begin{figure*}[!t]
\centering
\includegraphics[width=0.85\linewidth]{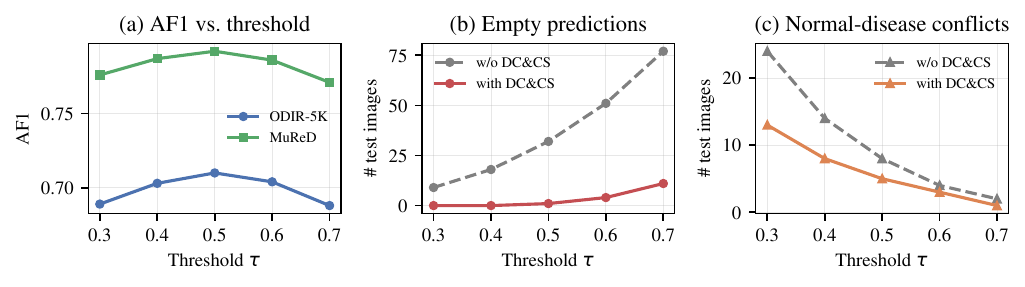}
\caption{Effect of the decision threshold $\tau$. (a) AF1 on both datasets.
(b) Empty predictions and (c) normal--disease conflicts among the 992 ODIR-5K
test images, with and without DC\&CS.}
\label{fig:threshold}
\end{figure*}
\subsubsection{Decision Threshold}
\label{sec:threshold}
\cref{fig:threshold}a shows that AF1 is stable for
$\tau\in[0.4,0.6]$ on both datasets. \cref{fig:threshold}b,c show how the number
of empty predictions and normal--disease conflicts on the 992 ODIR-5K test
images varies with $\tau$. Without the consistency terms, the number of empty
predictions grows rapidly with $\tau$ ({9}$\rightarrow${77}), and the number
of conflicts grows as $\tau$ decreases. With DC and CS, both remain low over the
whole range. The regularizers therefore do not merely shift the operating point
for $\tau=0.5$; they change the shape of the predicted probability vectors.

\subsubsection{Auxiliary-Task Weights}
\label{sec:auxiliary_weights}
\begin{figure}[!t]
\centering
\includegraphics[width=0.85\linewidth]{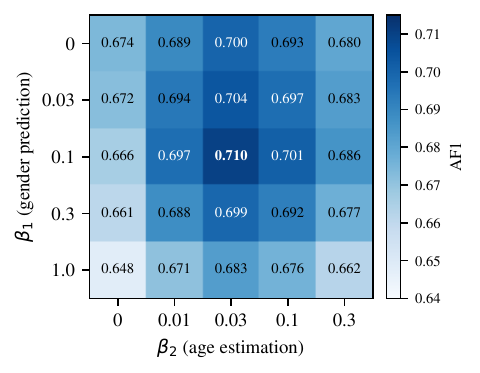}
\caption{AF1 on ODIR-5K for different auxiliary-task weights. The default
setting is shown in bold.}
\label{fig:beta}
\end{figure}

\cref{fig:beta} sweeps $\beta_1$ and $\beta_2$ on ODIR-5K. The corner
$\beta_1=\beta_2=0$ and the slices $\beta_2=0$ and $\beta_1=0$ correspond to the
``w/o GP\&AP'', ``with GP'', and ``with AP'' rows of Table~\ref{tab:ablation1},
respectively. Two trends are visible. First, age supervision is beneficial over
a broad range ($\beta_2\in[0.01,0.1]$), whereas gender supervision helps only
when combined with age supervision. This mirrors the pattern in
Table~\ref{tab:ablation1}. Second, large auxiliary weights ($\beta_1=1$ or $\beta_2=0.3$)
reduce AF1, indicating that demographic supervision acts as a regularizer that
should not dominate the disease objective. The default
$(\beta_1,\beta_2)=(0.1,0.03)$ lies in a flat high-performance region,
with AF1 within {2.2} points of the optimum in its $3\times3$ neighborhood.

\subsubsection{Contrastive Margin}
\label{sec:margin}
\begin{figure}[!t]
\centering
\includegraphics[width=\linewidth]{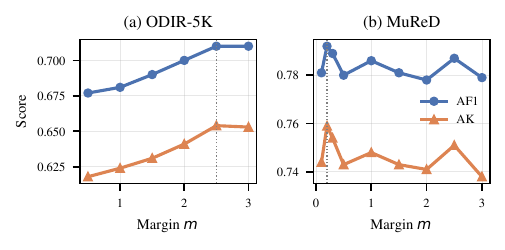}
\caption{Sensitivity to the contrastive margin $m$. Dotted lines mark the
selected values.}
\label{fig:margin}
\end{figure}

\cref{fig:margin} reports AF1 and AK for different margins $m$ in
\eqref{eq:negative}. On ODIR-5K, performance increases steadily with $m$ and
saturates at $m\ge2.5$. On MuReD, a much smaller margin ($m=0.2$) is preferred,
and performance fluctuates within approximately 1.5 points for larger margins.
We attribute this difference to dataset size: with only 1,764 training images,
a large margin forces disjoint-label samples apart too aggressively relative to
the small number of positive partners per anchor, which over-constrains the
embedding space.

\subsection{Computational Cost}
\label{sec:cost}
\cref{tab:cost} summarizes the cost of $C^2Net${}. The auxiliary heads add
approximately 0.39M parameters during training and are removed at inference.
The multi-label contrastive loss operates on the $32\times32$ distance matrix
of CLS tokens within a mini-batch, and the consistency terms operate on the
$32\times C$ logits, so their overhead is negligible compared with the encoder.
The deployed model therefore has the same parameter count and FLOPs as a
standard ViT-B/16 classifier.

\begin{table}[!t]
\centering
\caption{Model Complexity at $256\times256$ Input (GMACs per Image).}
\label{tab:cost}
\footnotesize
\setlength{\tabcolsep}{4pt}
\begin{adjustbox}{max width=\linewidth}
\begin{tabular}{lccc}
\toprule
 & Params (M) & GMACs & Throughput (img/s) \\
\midrule
$C^2Net${} (training)  & 86.25 & 23.20 & -- \\
$C^2Net${} (inference) & 85.85 & 23.20 & {412} \\
\midrule
Training time & \multicolumn{3}{l}{$\approx$3\,h (ODIR-5K), $\approx$1\,h (MuReD), 2$\times$V100} \\
\bottomrule
\end{tabular}
\end{adjustbox}
\end{table}

\FloatBarrier
\section{Conclusion}
\label{sec:conclusion}
We presented $C^2Net$, a unified framework for multi-label
ocular disease classification that jointly strengthens visual
representation learning and diagnostic coherence. By combining
disease classification with auxiliary age estimation and gender
prediction, the framework exploits demographic supervision
to enrich shared representations. Label-overlap-aware
contrastive learning and a label-specific focal loss further
address partial semantic agreement between samples and
imbalanced supervision. Complementary Default Classification
and Conflict Suppression objectives reduce unassigned and
contradictory predictions, extending the framework's focus
beyond individual label accuracy to the consistency of
the predicted diagnostic set.
Experiments on ODIR-5K and MuReD demonstrate higher mean
performance than the compared methods across all reported
metrics, including AF1 improvements of 2.2 and 6.2 percentage
points, respectively. Ablation studies further highlight
the benefits of joint demographic supervision and the
complementary effects of consistency regularization.
Together, these findings demonstrate the value of integrating
patient-related supervision, disease-label relationships,
and diagnostic constraints within a single learning framework,
supporting more comprehensive and coherent automated
multi-disease screening.

\bibliographystyle{IEEEtran}
\bibliography{main}
\end{document}